\documentclass[11pt]{article}

\usepackage[preprint]{acl}
\usepackage{times}
\usepackage{latexsym}
\usepackage[T1]{fontenc}
\usepackage[utf8]{inputenc}
\usepackage{microtype}
\usepackage{inconsolata}
\usepackage{amsmath}
\usepackage{amssymb}
\usepackage{amsthm}
\usepackage{booktabs}
\usepackage{graphicx}
\usepackage{xcolor}
\usepackage{enumitem}
\usepackage{xspace}
\usepackage{tikz}
\usetikzlibrary{arrows.meta,calc,positioning}
\usepackage{algorithm}
\usepackage{algpseudocode}

\newtheorem{proposition}{Proposition}
\newtheorem{corollary}{Corollary}
\newcommand{\method}{\textsc{Tessera}\xspace}
\newcommand{\cand}{\mathcal{C}}
\newcommand{\Fhat}{\widehat{F}}

\title{\method: Composing Structured Sparse Attention with Calibrated Coverage
for Long-Context Prefilling}

\author{
Xiaoze Li$^{1}$,
Sanye Liu$^{1}$,
Ziyan Zhang$^{2}$,
Zhi Yang$^{2}$,
Yang Wei$^{1}$\\
$^{1}$School of Computer Science and Engineering, Southeast University\\
$^{2}$School of Information Science and Engineering, Chongqing Jiaotong University
}

\begin{document}
\maketitle

\begin{abstract}
Dynamic sparse attention accelerates long-context prefilling by assigning
each head one structured pattern and estimating its indices online.  This is
a coarse decision: attention topology changes along prompts that mix prose,
code, and retrieved evidence, and heuristic budgets do not control how much
attention mass is lost.  We present \method, which treats a sparse
mask as a composition of structured primitives (sink and local bands, vertical
lines, diagonals, and key blocks) chosen per head and per prefill chunk.  A
shared probe estimates the attention mass each primitive covers, and mask
construction becomes a budgeted coverage problem that a cost-aware greedy
algorithm solves with a constant-factor guarantee.  A stopping threshold
calibrated by conformal risk control bounds the probability that the true
retained mass falls below a target, and a dual price allocates targets across
layers under a global latency budget.  A single kernel executes any composition,
and an output-error bound from key-block value statistics is never looser than
the value-norm bound.  On RULER and LongBench-64K, \method is the strongest
sparse method (85.8 and 44.3 versus 85.0 and 44.0) at a $2.10\times$ TTFT speedup,
and the only one whose under-coverage rate (4.6\%) stays within the 5\% risk
level.
\end{abstract}

\section{Introduction}

\begin{figure*}[t]
\centering
\resizebox{\textwidth}{!}{
\definecolor{tBand}{HTML}{2E5EAA}
\definecolor{tVert}{HTML}{D1495B}
\definecolor{tBlock}{HTML}{EDAE49}
\definecolor{tInk}{HTML}{1F2430}
\definecolor{tGrid}{HTML}{C8CCD4}
\def\ftiny{\fontsize{7}{8}\selectfont}
\begin{tikzpicture}[
  font=\sffamily\scriptsize,
  >=Latex,
  head/.style={anchor=west, text=tInk, font=\sffamily\scriptsize\bfseries},
  note/.style={text=tInk!70, font=\sffamily\ftiny, align=center},
]
\def\s{0.31}   
\newcommand{\cell}[3]{%
  \fill[#3] ({(#2-1)*\s},{-(#1)*\s}) rectangle ({#2*\s},{-(#1-1)*\s});}
\newcommand{\vcol}[4]{%
  \fill[tVert] ({(#1-1+#4)*\s-0.022},{-(#3)*\s}) rectangle
               ({(#1-1+#4)*\s+0.022},{-(#2-1)*\s});}

\node[head] at (-1.9,0.42) {Query chunks of one head compose different masks};
\foreach \r in {1,...,16} {
  \foreach \k in {1,...,\r} {
    \cell{\r}{\k}{tGrid!28}
  }
}
\foreach \r in {1,...,16} {
  \cell{\r}{1}{tBand!85}
  \cell{\r}{\r}{tBand!85}
  \ifnum\r>1 \pgfmathtruncatemacro{\km}{\r-1}\cell{\r}{\km}{tBand!85}\fi
}
\vcol{2}{6}{10}{0.35}\vcol{2}{6}{10}{0.65}
\vcol{4}{6}{10}{0.30}\vcol{4}{6}{10}{0.55}\vcol{4}{6}{10}{0.80}
\foreach \r in {11,...,16} {
  \cell{\r}{4}{tBlock}
  \cell{\r}{9}{tBlock}
}
\vcol{7}{11}{16}{0.40}\vcol{7}{11}{16}{0.70}
\foreach \r in {1,...,16} {
  \foreach \k in {1,...,\r} {
    \draw[white, line width=0.35pt]
      ({(\k-1)*\s},{-(\r)*\s}) rectangle ({\k*\s},{-(\r-1)*\s});
  }
}
\foreach \y in {5,10}
  \draw[tInk, line width=0.8pt] (-0.12,{-\y*\s}) -- ({16*\s+0.12},{-\y*\s});
\node[note, anchor=east, text=tInk, align=right] at (-0.15,{-2.5*\s})
  {chunk 1\\prose};
\node[note, anchor=east, text=tInk, align=right] at (-0.15,{-7.5*\s})
  {chunk 2\\code};
\node[note, anchor=east, text=tInk, align=right] at (-0.15,{-13*\s})
  {chunk 3\\multi-doc QA};
\draw[->, tInk!60, line width=0.5pt] (0,{-16*\s-0.18}) -- ({16*\s},{-16*\s-0.18})
  node[midway, below, note] {key blocks};
\draw[->, tInk!60, line width=0.5pt] ({16*\s+0.2},0) -- ({16*\s+0.2},{-16*\s})
  node[midway, right, note, align=left] {query\\blocks};

\begin{scope}[shift={(-1.9,{-16*\s-0.85})}]
  \fill[tBand!85] (0,-0.07) rectangle (0.18,0.07);
  \node[note, anchor=west] at (0.22,0) {sink + local band};
  \fill[tVert] (2.25,-0.07) rectangle (2.3,0.07);
  \node[note, anchor=west] at (2.36,0) {vertical lines};
  \fill[tBlock] (3.95,-0.07) rectangle (4.13,0.07);
  \node[note, anchor=west] at (4.17,0) {key blocks};
  \fill[tGrid!28] (5.55,-0.07) rectangle (5.73,0.07);
  \node[note, anchor=west] at (5.77,0) {skipped};
\end{scope}

\def\xo{8.6}   
\def\Lb{6.0}    
\node[head] at (7.1,0.42) {Greedy composition stops at calibrated coverage};
\node[note, anchor=west] at (7.1,0.02)
  {estimated coverage $\widehat F$ of each chunk, primitives in greedy order};

\newcommand{\seg}[4]{
  \fill[#4] ({\xo+#2*\Lb},{#1-0.15}) rectangle ({\xo+#3*\Lb},{#1+0.15});
  \draw[white, line width=0.6pt] ({\xo+#3*\Lb},{#1-0.15}) -- ({\xo+#3*\Lb},{#1+0.15});}
\foreach \y/\lab in {-0.75/chunk 1, -1.75/chunk 2, -2.75/chunk 3}
  \node[note, anchor=east, text=tInk] at ({\xo-0.1},\y) {\lab};
\seg{-0.75}{0}{0.93}{tBand!85}
\seg{-1.75}{0}{0.55}{tBand!85}\seg{-1.75}{0.55}{0.88}{tVert}
\seg{-2.75}{0}{0.54}{tBand!85}\seg{-2.75}{0.54}{0.70}{tBlock}
\seg{-2.75}{0.70}{0.81}{tBlock}\seg{-2.75}{0.81}{0.89}{tVert}
\node[note, anchor=west, text=tInk] at ({\xo+0.93*\Lb+0.08},-0.75) {0.93};
\node[note, anchor=west, text=tInk] at ({\xo+0.88*\Lb+0.08},-1.75) {0.88};
\node[note, anchor=west, text=tInk] at ({\xo+0.89*\Lb+0.08},-2.75) {0.89};
\foreach \b in {0.54,0.70,0.81}
  \node[note, text=white, anchor=east, inner sep=1pt] at ({\xo+\b*\Lb-0.03},-2.75) {\b};
\draw[tInk, dashed, line width=0.7pt] ({\xo+0.86*\Lb},-0.4) -- ({\xo+0.86*\Lb},-3.3);
\node[note, text=tInk, anchor=north west, inner sep=1pt] at ({\xo+0.86*\Lb+0.03},-3.55)
  {$\hat\lambda=0.86$};
\draw[tInk!50, dotted, line width=0.8pt] ({\xo+0.80*\Lb},-0.4) -- ({\xo+0.80*\Lb},-3.3);
\node[note, anchor=north east, inner sep=1pt] at ({\xo+0.80*\Lb-0.03},-3.55)
  {target $\tau=0.80$};
\draw[tInk!40, line width=0.4pt] (\xo,-3.3) -- ({\xo+\Lb},-3.3);
\foreach \v in {0,0.5}
  \node[note] at ({\xo+\v*\Lb},-3.45) {\v};
\node[note] at ({\xo+\Lb},-3.45) {1};

\node[note, anchor=north west, align=left, text=tInk] at (7.1,-3.95)
  {$\hat\lambda$ comes from conformal risk control on dense calibration runs:\\
   true coverage falls below $\tau$ with probability at most $\alpha$.};
\node[note, anchor=north west, align=left, text=tInk] at (7.1,-4.6)
  {All primitives of a query block are merged into one block-index list\\
   and executed by a single sparse kernel launch per layer.};
\end{tikzpicture}}
\caption{Overview of \method on one attention head.  \textbf{Left:} the prompt
is prefilled in three query chunks, and each chunk composes its own mask from
structured primitives.  Prose (chunk~1) is covered by the sink and local band;
code (chunk~2) adds two groups of vertical lines at delimiter and definition
positions; multi-document question answering (chunk~3) adds two evidence key
blocks and one vertical group.  \textbf{Right:} the probe-estimated coverage
$\Fhat$ grows as greedy adds primitives in order of coverage per unit cost, and
composition stops once $\Fhat$ reaches the calibrated threshold
$\hat\lambda=0.86$, which keeps the probability that true coverage falls below
$\tau=0.80$ at most $\alpha$.  A single-pattern assignment would have to cover
all three chunks with the same primitive type.}
\label{fig:overview}
\end{figure*}
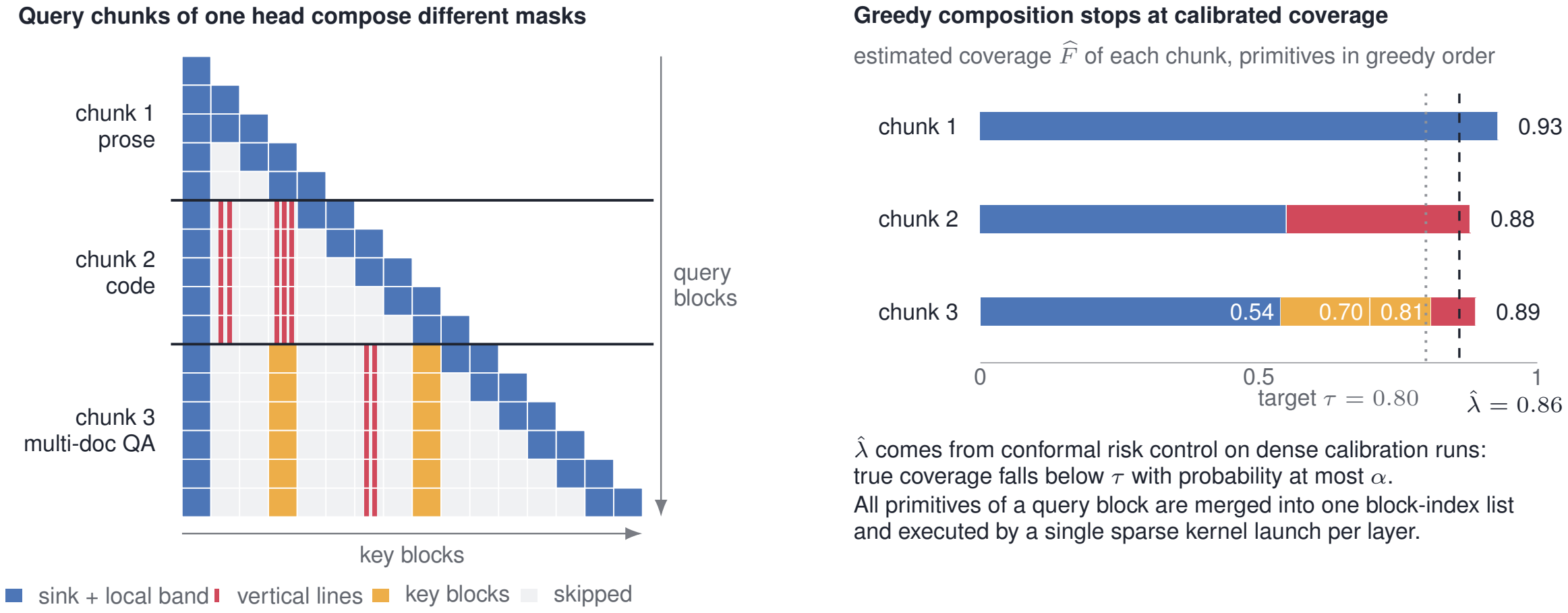

Long-context language models answer questions over documents, read code
repositories, and retrieve facts from hundreds of thousands of tokens.
Processing such a prompt
before the first output token, the prefill phase, requires attention over all
causal query--key pairs.  Exact kernels such as FlashAttention
\citep{dao2022flashattention,dao2024flashattention2} reduce memory traffic
but not the quadratic arithmetic, so time to first token grows quickly with
length \citep{fu2024challenges}.

Dynamic sparse attention reduces this cost after training by computing only
query--key pairs that are likely to carry attention mass.
MInference assigns each head one of three structured patterns offline (A-shape,
vertical-slash, or block-sparse) and estimates the pattern's indices for each
prompt \citep{jiang2024minference}.  FlexPrefill selects a pattern per head and
prompt and sets its budget by a cumulative-attention threshold
\citep{lai2025flexprefill}; SampleAttention and XAttention estimate important
columns or blocks from sampled or antidiagonal scores
\citep{zhu2024sampleattention,xu2025xattention}.  These methods share a common
decision unit: one pattern per head, applied to the whole prompt, with a budget
set by a heuristic threshold on a probe estimate.

This decision unit leaves three gaps.  First, attention topology changes
\emph{within} a prompt.  A head that is local on prose can attend to delimiters
in code and to a few distant evidence blocks in multi-document question
answering, and the best mask is often a \emph{mixture} of pattern types rather
than any single one.  Second, a threshold on a probe estimate does not control
the quantity it targets: the probe sees only a few queries, so the true
retained mass can fall well below the threshold on exactly the prompts where
sparsity is risky.  Third, per-layer budgets are set independently of how
attention errors propagate, and heterogeneous patterns fragment execution
into many kernel launches.

We present \method, which replaces pattern selection with \emph{mask
composition} (Figure~\ref{fig:overview}).  For each head and prefill chunk, a
shared probe estimates how much attention mass each structured primitive
covers.  Building the mask is then a budgeted coverage problem whose objective
is monotone submodular, so a cost-aware greedy algorithm yields a nested
sequence of masks with a constant-factor guarantee.  Where to stop along this
sequence is decided by a threshold calibrated with conformal risk control
\citep{angelopoulos2024crc}, which bounds the probability that the true
retained mass falls below a target.  A Lagrangian price allocates coverage
targets across layers to meet a global latency budget, and all primitives are
rasterized into one block-index format executed by a single kernel.

Our contributions are:
\begin{itemize}[leftmargin=*,nosep]
  \item \textbf{Mask composition:} a formulation of post-training sparse
  prefill as chunk-wise budgeted coverage over structured primitives, solved
  by cost-aware greedy with a $(1-e^{-c/B})$ guarantee for every prefix.
  \item \textbf{Calibrated coverage:} a stopping rule calibrated by conformal
  risk control that bounds the probability of under-coverage without
  distributional assumptions beyond exchangeability, with an audited adaptive
  update for distribution shift.
  \item \textbf{Global allocation and unified execution:} a dual-price
  allocation of coverage targets across layers and a single-kernel execution
  format for arbitrary compositions.
  \item \textbf{A tighter output bound:} an exact decomposition of the
  attention-output error that yields a computable bound from key-block value
  statistics, never looser than the value-norm bound.
\end{itemize}

\section{Preliminaries}
\label{sec:prelim}

\paragraph{Prefill attention.}
For one causal head with $Q,K,V\in\mathbb{R}^{n\times d}$, exact attention is
\begin{equation}
  O = AV,\qquad A=\operatorname{softmax}\bigl(QK^\top/\sqrt{d}+C\bigr),
  \label{eq:dense}
\end{equation}
where $C$ is the causal mask.  A sparse mask $M$ assigns each query $i$ a key
set $M_i$; the sparse output renormalizes attention on $M_i$, giving
$\tilde o_i=\sum_{j\in M_i}a_{ij}v_j/m_i$ with retained mass
$m_i=\sum_{j\in M_i}a_{ij}$.

\paragraph{Chunked prefill.}
Serving systems split long prompts into query chunks and process them in
sequence, which bounds activation memory and lets prefill interleave with
decoding \citep{kwon2023vllm,agrawal2024sarathi}.  Chunk $c$ contains queries
$Q_c$ and attends to all keys up to its last position.  We partition queries
and keys into blocks of $b$ tokens and write $\mathcal{Q}_c$ for the query
blocks of chunk $c$.

\paragraph{Coverage.}
For a chunk $c$ and mask $M$, the chunk coverage is the mean retained mass
\begin{equation}
  F_c(M)=\frac{1}{|Q_c|}\sum_{i\in Q_c} m_i(M)\in[0,1].
  \label{eq:coverage}
\end{equation}
Given a target $\tau$ and risk level $\alpha$, we seek a cheap mask such that
$\Pr[F_c(M)<\tau]\leq\alpha$ over prompts.  Coverage controls the output error
(Proposition~\ref{prop:bound}), and its computation does not depend on the
pattern type, which is what allows patterns to be mixed.

\section{\method}
\label{sec:method}

\subsection{Structured Primitives}

The candidate pool $\cand_c$ of a chunk contains four primitive types, each
aligned with an efficient sparse kernel \citep{jiang2024minference}:
\begin{itemize}[leftmargin=*,nosep]
  \item \textbf{Sink and local band} $\Lambda_w$: the first key block and the
  $w$ key blocks preceding each query block.
  \item \textbf{Vertical groups} $V_J$: a set $J$ of key positions attended by
  every query of the chunk, such as delimiters or definitions.
  \item \textbf{Slash groups} $D_O$: a set $O$ of relative offsets, covering
  the diagonals $j=i-o$ for $o\in O$.
  \item \textbf{Key blocks} $B_k$: the key block $k$ for every query block of
  the chunk, which captures distant evidence spans.
\end{itemize}
Each primitive $p$ has a cost $c(p)$ measured on the target hardware as its
kernel time per query block in the unified format of
Section~\ref{sec:execution}.  The cost of a set is $c(S)=\sum_{p\in S}c(p)$;
this overestimates the cost of overlapping primitives, whose shared keys are
computed once.

\subsection{Chunk-wise Shared Probe}
\label{sec:probe}

For chunk $c$, \method selects $r$ probe queries $I_c$: the last $r/2$
positions of the chunk and $r/2$ positions spaced uniformly within it.  It
computes
\begin{equation}
  P_c=\operatorname{softmax}\bigl(Q[I_c]\,K_{\leq c}^\top/\sqrt{d}+C\bigr)
  \in\mathbb{R}^{r\times N_c},
  \label{eq:probe}
\end{equation}
where $K_{\leq c}$ contains the $N_c$ keys visible to the chunk.  Candidate
primitives are read off $P_c$: vertical groups from the largest column sums,
slash groups from the largest diagonal sums, and key blocks from the largest
block sums; the band is always a candidate.  The probe estimate of coverage is
\begin{equation}
  \Fhat_c(S)=\frac{1}{r}\sum_{i\in I_c}\ \sum_{j\in\operatorname{cov}_i(S)}
  (P_c)_{ij},
  \label{eq:fhat}
\end{equation}
where $\operatorname{cov}_i(S)$ is the set of keys that primitives in $S$
assign to query $i$.  When the next chunk arrives, block sums and value
statistics for earlier keys are reused, so each key block is summarized once.

\subsection{Mask Composition as Budgeted Coverage}
\label{sec:compose}

Equation~\ref{eq:fhat} is a weighted coverage function: each probe entry
contributes its weight once, however many primitives cover it.  It is
therefore monotone and submodular in $S$ \citep{nemhauser1978analysis}.
\method builds a nested sequence of masks by cost-aware greedy: starting from
$S_0=\emptyset$, it adds
\begin{equation}
  p_k=\arg\max_{p\in\cand_c\setminus S_{k-1}}
  \frac{\Fhat_c(S_{k-1}\cup\{p\})-\Fhat_c(S_{k-1})}{c(p)},
  \label{eq:greedy}
\end{equation}
so that $S_k=S_{k-1}\cup\{p_k\}$.  Lazy evaluation keeps the cost of
recomputing marginal gains low, because gains can only shrink.  For a
stopping threshold $\lambda$, the selected mask is
\begin{equation}
  S_c(\lambda)=S_{k^\star},\qquad
  k^\star=\min\{k:\Fhat_c(S_k)\geq\lambda\},
  \label{eq:stop}
\end{equation}
and the chunk falls back to dense attention when no prefix reaches $\lambda$
before its cost exceeds the dense cost.  Because the sequence is nested,
raising $\lambda$ can only add primitives, so the true coverage
$F_c(S_c(\lambda))$ is nondecreasing in $\lambda$.  This monotonicity is what
the calibration in Section~\ref{sec:crc} requires.

\begin{algorithm}[t]
\caption{\method for one layer and one prefill chunk $c$.}
\label{alg:tessera}
\small
\begin{algorithmic}[1]
\For{each head $h$ \textbf{in parallel}}
  \State Compute the probe $P_c$ (Eq.~\ref{eq:probe}); extract $\cand_c$
  \State $S\gets\emptyset$
  \While{$\Fhat_c(S)<\hat\lambda_{\ell,h}$}
    \State Add the primitive with the largest gain per cost
    \If{$c(S)\geq c(\text{dense})$} $S\gets$ dense; \textbf{break} \EndIf
  \EndWhile
  \State Rasterize $S$ into block and residual index lists
\EndFor
\State Execute all heads with one sparse kernel launch
\State With probability $\rho$, audit one head densely and update
$\hat\lambda$ (Eq.~\ref{eq:aci})
\end{algorithmic}
\end{algorithm}

\subsection{Calibrated Stopping}
\label{sec:crc}

The threshold $\lambda$ trades cost against the risk of under-coverage, and
the probe estimate $\Fhat_c$ can be optimistic.  \method sets $\lambda$ by
conformal risk control \citep{angelopoulos2024crc}.  For each layer and head,
calibration prompts are prefilled densely, and every calibration unit $u$, a
chunk of one prompt, records the greedy sequence and the true coverage of each
prefix.  The loss of a threshold is
\begin{equation}
  L_u(\lambda)=\mathbf{1}\bigl[F_u(S_u(\lambda))<\tau_u\bigr],
  \label{eq:loss}
\end{equation}
where $\tau_u$ is the coverage target of the unit's layer, equal to $\tau$
unless the allocation of Section~\ref{sec:alloc} assigns layer targets
$\tau_\ell$.
which is nonincreasing in $\lambda$ and is zero once $\lambda$ exceeds every
reachable estimate, because the unit then runs densely.  With $n$ units and
empirical risk $\widehat R_n(\lambda)=\frac1n\sum_uL_u(\lambda)$, the
calibrated threshold is
\begin{equation}
  \hat\lambda=\inf\Bigl\{\lambda:\ \tfrac{n}{n+1}\widehat R_n(\lambda)
  +\tfrac{1}{n+1}\leq\alpha\Bigr\}.
  \label{eq:lambda}
\end{equation}
Units are grouped by layer, head, and chunk-length bucket, with one unit per
prompt in each group, so that units within a group are exchangeable when
prompts are drawn independently.

\paragraph{Audited adaptation under shift.}
Exchangeability fails when the deployment distribution differs from the
calibration set.  \method then audits a small random fraction $\rho$ of
head--chunk units with dense attention, which reveals their true coverage, and
adapts the target risk level online in the manner of adaptive conformal
inference \citep{gibbs2021aci}:
\begin{equation}
\begin{aligned}
  \alpha_{t+1}&=\alpha_t+\gamma\bigl(\alpha-\tilde e_t\bigr),\\
  \tilde e_t&=\rho^{-1}\,\mathbf{1}[\text{audited}]\;\mathbf{1}[F_t<\tau_t],
\end{aligned}
\label{eq:aci}
\end{equation}
recomputing $\hat\lambda$ from Equation~\ref{eq:lambda} at level $\alpha_t$.
The importance weight makes $\tilde e_t$ an unbiased estimate of the
under-coverage indicator, so the update tracks the realized error rate while
auditing only a fraction $\rho$ of units.

\subsection{Global Allocation of Coverage Targets}
\label{sec:alloc}

Layers differ in how strongly attention errors affect the output.  On the
calibration set, \method estimates a sensitivity $w_\ell$ for each layer as the
increase in the KL divergence of the final next-token distribution when the
attention output of layer $\ell$ is perturbed by noise matched in norm to its
sparse error.  For each candidate target $\tau$ in a grid $\mathcal{T}$, it
also records the mean output error $\bar\varepsilon_\ell(\tau)$ and the mean
latency $\bar t_\ell(\tau)$ of layer $\ell$.  Targets are then allocated by
\begin{equation}
  \min_{\{\tau_\ell\}}\ \sum_\ell w_\ell\,\bar\varepsilon_\ell(\tau_\ell)
  \quad\text{s.t.}\quad \sum_\ell\bar t_\ell(\tau_\ell)\leq T.
  \label{eq:alloc}
\end{equation}
For a price $\mu\geq0$, the Lagrangian separates across layers, and each layer
picks $\arg\min_{\tau\in\mathcal{T}}w_\ell\bar\varepsilon_\ell(\tau)+\mu\bar
t_\ell(\tau)$.  Bisection on the single scalar $\mu$ meets the global latency
budget $T$; every allocation obtained this way is optimal for the latency it
attains.  The allocation is computed offline per context-length bucket, so it
adds no online cost.

\subsection{Unified Execution}
\label{sec:execution}

Mixing primitive types within a head would fragment execution if each type
ran its own kernel.  \method instead rasterizes every composition into one
format.  For each query block, the format stores a sorted list of key blocks,
which collects the band and all key-block primitives, and a residual list of
key positions from vertical and slash groups that fall outside the listed
blocks.  A single kernel processes the block list with FlashAttention-style
tiling and then gathers the residual keys, accumulating both into the same
online softmax, so each selected key is counted exactly once.  All heads of a
layer share one launch, and query blocks are ordered by work to balance
thread blocks.  Probing, candidate extraction, greedy composition, and
rasterization all count toward end-to-end latency.

\section{Analysis}
\label{sec:analysis}

\begin{proposition}[Greedy prefixes]
\label{prop:greedy}
Let $\mathrm{OPT}(B)=\max\{\Fhat_c(S):c(S)\leq B\}$.  For every budget $B>0$
and every greedy prefix $S_k$,
\[
  \Fhat_c(S_k)\geq\bigl(1-e^{-c(S_k)/B}\bigr)\,\mathrm{OPT}(B).
\]
\end{proposition}
\noindent
The bound holds simultaneously for all prefixes, so it applies whatever
threshold the calibration selects: once the prefix has spent the budget $B$
of the best mask, it covers at least a $1-1/e$ fraction of that mask's
estimated mass \citep{wolsey1982analysis}.  Proofs of all results are in
Appendix~\ref{app:proofs}.

\begin{proposition}[Calibrated coverage]
\label{prop:crc}
If the calibration units and a test unit of the same group are exchangeable,
then the threshold of Equation~\ref{eq:lambda} satisfies
$\Pr\bigl[F_{\mathrm{test}}(S_{\mathrm{test}}(\hat\lambda))<\tau\bigr]
\leq\alpha$.
\end{proposition}
\noindent
The guarantee is marginal over prompts and holds for any probe quality; a
poor probe raises $\hat\lambda$ and the cost, not the risk.

\begin{proposition}[Output error]
\label{prop:bound}
For query $i$ with retained set $M_i$ and mass $m_i$,
\[
  o_i-\tilde o_i=(1-m_i)\,\bigl(\bar o_i^{\mathrm{out}}-\tilde o_i\bigr),
\]
where $\bar o_i^{\mathrm{out}}$ is the attention-weighted mean of the omitted
values.  Consequently, if each key block $\beta$ stores its mean value
$\mu_\beta$ and radius $r_\beta=\max_{j\in\beta}\lVert v_j-\mu_\beta\rVert_2$,
\[
  \lVert o_i-\tilde o_i\rVert_2\leq(1-m_i)\,D_i,
\]
with $D_i=\min\bigl(2V_{\max},\ \max_{\beta}\lVert\mu_\beta-\tilde o_i
\rVert_2+r_\beta\bigr)$, the maximum taken over blocks with an omitted key
and $V_{\max}=\max_j\lVert v_j\rVert_2$.
\end{proposition}
\noindent
The usual bound $2(1-m_i)V_{\max}$ treats every omitted value as maximally far
from the output.  Proposition~\ref{prop:bound} instead measures the distance
between the omitted values and the sparse output, which is small when omitted
blocks carry values similar to the retained ones, and it is never looser.

\begin{corollary}
\label{cor:chunk}
Under the conditions of Proposition~\ref{prop:crc}, with probability at least
$1-\alpha$ the mean output error of the test chunk is at most
$(1-\tau)\max_{i\in Q_c}D_i$.
\end{corollary}

\begin{table*}[t]
\centering
\small
\begin{tabular}{@{}lccccc@{}}
\toprule
Method & RULER$\uparrow$ & LongBench-64K$\uparrow$ & TTFT speedup$\uparrow$ &
QK density (\%) & Under-coverage (\%)$\downarrow$ \\
\midrule
Dense FlashAttention-2 & 86.5 & 44.8 & $1.00\times$ & 100.0 & 0.0 \\
\midrule
Sink + local window & 80.9 & 41.3 & $\mathbf{2.32\times}$ & 19.8 & 30.1 \\
MInference & 83.0 & 42.7 & $2.18\times$ & 23.5 & 18.7 \\
FlexPrefill & 84.1 & 43.5 & $2.02\times$ & 27.8 & 12.4 \\
SampleAttention & 83.7 & 43.1 & $2.09\times$ & 25.9 & 15.1 \\
XAttention & 84.4 & 43.7 & $1.94\times$ & 29.3 & 10.8 \\
DHSA & 85.0 & 44.0 & $2.06\times$ & 25.0 & 8.2 \\
\method & \textbf{85.8} & \textbf{44.3} & $2.10\times$ & 26.8 & \textbf{4.6} \\
\bottomrule
\end{tabular}
\caption{Main results at 64K tokens, macro-averaged over tasks and then
averaged over two models and three calibration seeds; per-length RULER
results are in Figure~\ref{fig:length}.  TTFT speedup is relative to dense
FlashAttention-2.  QK density is the share of dense causal QK products that are
actually computed, and under-coverage is the share of head--chunk units whose
true coverage falls below their target (Section~\ref{sec:setup}).
Bold marks the best sparse method in each column with a preferred direction;
dense attention is the quality reference.}
\label{tab:main}
\end{table*}

\paragraph{Overhead.}
The probe costs $O(rN_cd)$ per head and chunk, so over a prompt of $C$ chunks
it costs $O(rCnd)$, a fraction of order $rC/n$ of dense attention.  Candidate
extraction is a linear scan of $P_c$, and lazy greedy evaluates few marginal
gains because the candidate pool is small.

\section{Experiments}
\label{sec:experiments}

\subsection{Setup}
\label{sec:setup}

\paragraph{Models and hardware.}
We evaluate Llama-3.1-8B-Instruct \citep{grattafiori2024llama} and
Qwen2.5-7B-Instruct \citep{yang2024qwen25} on a single NVIDIA H100 SXM 80GB
GPU in BF16.  Qwen2.5-7B uses its native RoPE at 16K and 32K and YaRN
\citep{peng2024yarn} with factor 4 over its original 32,768 positions at 64K
and 128K; at each length, all methods use the same model configuration.  The
unified sparse kernel of Section~\ref{sec:execution} is implemented in Triton
\citep{tillet2019triton}.  Prompts are prefilled in chunks of 4,096 tokens
with blocks of 64 tokens.  Sparsity is applied only during prefill; decoding
is greedy and identical for all methods.

\paragraph{Benchmarks.}
RULER \citep{hsieh2024ruler} contributes all 13 tasks, generated natively at
16K, 32K, 64K, and 128K tokens, with 500 test samples per length.
LongBench-64K is built from eight LongBench tasks \citep{bai2024longbench}:
NarrativeQA, Qasper, MultiFieldQA, HotpotQA, 2WikiMQA, MuSiQue, LCC, and
RepoBench-P.  Each official input is extended to 64K tokens with task-matched
distractor content that contains no answer, so the results are not
comparable to the original LongBench.  Unless stated otherwise, results are at
64K tokens; each benchmark score is the macro average over its tasks, then
averaged over the two models and three calibration seeds.

\paragraph{Calibration.}
Calibration is run separately for each benchmark suite and model.  For RULER,
we sample 256 prompts, stratified over tasks, from an independently generated
calibration pool; for LongBench-64K, we sample 256 prompts from a
LongBench-64K pool that does not overlap with the test set.  Calibration
uses only dense attention on the prompts, never answer labels, and thresholds
are grouped by layer, head, and length bucket rather than by subtask.  The
seeds 17, 23, and 41 control the sampling of calibration prompts, tie-breaking
during calibration, and, in the shift experiment, the order of the prompt
stream and the audit schedule; the test sets are fixed, and decoding is
deterministic.

\paragraph{\method configuration.}
The probe uses $r=64$ queries.  The candidate pool of each head and chunk
holds 25 primitives: the sink and local band, 4 vertical groups, 4 slash
groups, and 16 key blocks.  The coverage target is $\tau=0.80$ at risk level
$\alpha=0.05$.  Layer targets are allocated from the grid
$\mathcal{T}=\{0.70,0.75,\dots,0.95\}$ by Equation~\ref{eq:alloc}, with
latency budgets of 20\%, 30\%, 40\%, and 50\% of dense prefill latency.  The
audited adaptation uses $\rho=0.01$ and $\gamma=0.005$.
Table~\ref{tab:config} collects the configuration.

\paragraph{Metrics.}
TTFT runs from submitting the tokenized input to the model until the first
generated token is available after GPU synchronization.  It includes
probing, composition, rasterization, sparse or dense prefill, audits, and the
first decoding step, and excludes tokenization, model loading, compilation,
and offline calibration.  QK density is, per sample, the number of prefill QK
dot products actually executed divided by the number in dense causal
attention; the numerator counts probe products, sparse attention, recomputed
products, and dense audits.  Operations other than QK products, such as the
learned routing modules of some baselines, are not counted in density but
their time is included in TTFT.  Under-coverage is the share of head--chunk
units whose selected sparse mask has true dense-attention coverage
$F_u(M_u)<\tau_u$.  An audited unit is judged by the sparse mask it would have
used before the audit, so auditing cannot lower the measured risk.

\paragraph{Baselines.}
We compare with dense FlashAttention-2 \citep{dao2024flashattention2}, a
static sink-plus-local-window mask \citep{xiao2024streamingllm}, MInference
\citep{jiang2024minference}, FlexPrefill \citep{lai2025flexprefill},
SampleAttention \citep{zhu2024sampleattention}, XAttention
\citep{xu2025xattention}, and DHSA \citep{xionglong}.  To isolate the
contribution of composition, we also run \method restricted to a single
primitive type per head and chunk, with the same probe, calibration, and
kernel.

\subsection{Main Results}
\label{sec:main}

Table~\ref{tab:main} compares \method with dense attention and six sparse
baselines.  \method has the highest quality among sparse methods on both
benchmarks, 85.8 on RULER and 44.3 on LongBench-64K, which is 0.7 and 0.5 points
below dense attention and 0.8 and 0.3 points above the strongest baseline,
DHSA.  It is also the only sparse method whose under-coverage rate, 4.6\%,
stays within the risk level $\alpha=5\%$ targeted by calibration
(Proposition~\ref{prop:crc}).  DHSA follows at 8.2\%, MInference,
FlexPrefill, SampleAttention, and XAttention miss the coverage target on
10.8--18.7\% of units, and the static mask on 30.1\%.

The speed comparison is more mixed.  At $2.10\times$, \method is faster than
FlexPrefill, XAttention, and DHSA, on par with SampleAttention
($2.09\times$), and slower than
MInference ($2.18\times$) and the static sink-plus-local mask
($2.32\times$), which compute fewer query--key pairs (23.5\% and 19.8\%)
at a cost of 2.8 and 4.9 RULER points.  \method computes more pairs than
DHSA (26.8\% vs.\ 25.0\%) yet is faster ($2.10\times$ vs.\ $2.06\times$),
and it is faster than FlexPrefill and XAttention while computing fewer
pairs.  This is consistent with the single-launch execution of
Section~\ref{sec:execution} keeping per-pair cost low despite mixed
primitive types.

\subsection{Scaling with Context Length}
\label{sec:length}

\begin{figure}[t]
\centering
\includegraphics[width=\columnwidth]{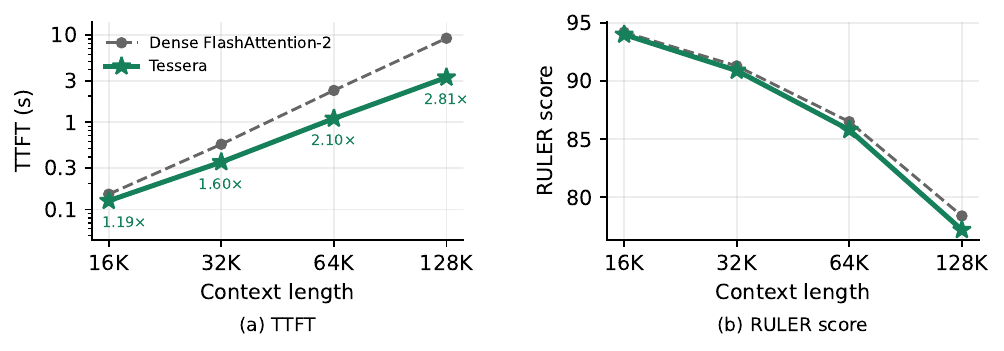}
\caption{TTFT and RULER score of dense FlashAttention-2 and
\method from 16K to 128K tokens.  Labels in (a) give the speedup of \method.}
\label{fig:length}
\end{figure}

Figure~\ref{fig:length} reports TTFT and RULER score from 16K to
128K tokens (values in Table~\ref{tab:length}).  The speedup of \method grows
with length, from $1.19\times$ at 16K to $1.60\times$, $2.10\times$, and
$2.81\times$ at 32K, 64K, and 128K, reducing TTFT at 128K from 9.2 to 3.3
seconds.  This is the expected trend for a method whose overhead is linear in
length, $O(rCnd)$, while the attention it removes is quadratic: at 16K, the
probe and composition offset much of the saving.  The RULER gap to dense
attention also grows with length, from 0.2 points at 16K to 0.4, 0.7, and 1.2
points at 32K, 64K, and 128K, so longer prompts trade a larger speedup for a
modestly larger quality loss.

\subsection{Coverage Calibration}
\label{sec:calib}

\begin{table}[t]
\centering
\small
\setlength{\tabcolsep}{4pt}
\begin{tabular}{@{}lcc@{}}
\toprule
Stopping rule & Under-cov.$\downarrow$ & QK density \\
\midrule
\multicolumn{3}{@{}l}{\emph{IID: non-code tasks}} \\
Raw probe threshold & 14.7 & 22.9 \\
CRC & \textbf{4.6} & 26.8 \\
\midrule
\multicolumn{3}{@{}l}{\emph{Shifted: code tasks}} \\
Raw probe threshold & 21.8 & -- \\
Frozen CRC & 11.6 & 26.9 \\
CRC + audited adaptation & \textbf{5.5} & 29.7 \\
\bottomrule
\end{tabular}
\caption{Coverage calibration on LongBench-64K at $\tau=0.80$ and
$\alpha=5\%$, with layer allocation disabled.  The raw rule stops at the first
prefix with $\Fhat\geq\tau$; CRC stops at $\hat\lambda$
(Equation~\ref{eq:lambda}); adaptation audits 1\% of units
(Equation~\ref{eq:aci}), and its density includes 1.0 point of dense audits.
Both columns are in \%.}
\label{tab:calib}
\end{table}

\paragraph{Setup.}
This experiment isolates the stopping rule, so the layer allocation is
disabled and every unit has target $\tau=0.80$.  The raw rule stops at the
first greedy prefix with $\Fhat(S_k)\geq\tau$, falling back to dense
attention if none is found before the dense cost, and applies no conformal
correction.  To test shift without confounding it with length, we use a
fixed-length domain shift: thresholds are calibrated on the six non-code
LongBench-64K tasks and deployed on the two code tasks, LCC and RepoBench-P,
all at 64K tokens.  Frozen CRC applies the non-code thresholds unchanged.
Adaptive CRC audits each unit with probability 1\%; the first 200 shifted
prompts serve as an adaptation period, and we report the following 800.

\paragraph{Results.}
On IID prompts, stopping once the probe estimate reaches the target leaves
14.7\% of units under-covered, about three times the risk level, which
indicates that the probe estimate is optimistic.  Conformal risk control
raises the threshold and brings under-coverage to 4.6\%, within
$\alpha=5\%$ as Proposition~\ref{prop:crc} predicts, for 3.9 more points of
QK density.  Under the shift to code, exchangeability no longer holds: the
raw rule under-covers 21.8\% of units and frozen CRC 11.6\%.  Audited
adaptation brings the rate to 5.5\%, close to the target, at a density of
29.7\% against 26.9\% for frozen CRC; 1.0 point of the increase is the dense
audits themselves and 1.8 points come from the higher adapted thresholds.
On IID prompts, the same adaptation leaves under-coverage essentially
unchanged at 4.7\%.

\subsection{Ablations}
\label{sec:ablation}

\begin{table}[t]
\centering
\small
\setlength{\tabcolsep}{3pt}
\begin{tabular}{@{}lccc@{}}
\toprule
Variant & LongB.$\uparrow$ & Speedup$\uparrow$ & Under-cov.$\downarrow$ \\
\midrule
\method & \textbf{44.3} & $2.10\times$ & \textbf{4.6} \\
Single primitive & 43.7 & $1.83\times$ & 4.8 \\
One mask per prompt & 43.5 & $2.04\times$ & 9.1 \\
$-$ conformal calib. & 43.9 & $\mathbf{2.25\times}$ & 14.7 \\
$-$ sensitivity allocation & 43.8 & $2.10\times$ & 4.7 \\
Per-primitive kernels & \textbf{44.3} & $1.74\times$ & \textbf{4.6} \\
\bottomrule
\end{tabular}
\caption{Ablations.  Single primitive allows one primitive type per head and
chunk; one mask per prompt composes one mask for the whole prompt instead
of one per chunk; per-primitive kernels execute the same masks with one
kernel per primitive type.  All variants are measured on the
LongBench-64K test split; LongB.\ is its score and under-coverage is in \%.}
\label{tab:ablation}
\end{table}

Table~\ref{tab:ablation} removes one component at a time.  Composition helps
both quality and speed: restricting each head and chunk to a single primitive
type costs 0.6 LongBench-64K points and lowers the speedup from $2.10\times$ to
$1.83\times$, because a single type needs more query--key pairs to reach the
calibrated coverage.  Composing one mask for the whole prompt instead of one
per chunk costs 0.8 points and raises under-coverage to 9.1\%, since a mask
that covers the prompt on average leaves individual chunks under-covered.
Removing conformal calibration gives the fastest variant ($2.25\times$) but
under-covers 14.7\% of units, the same rate as the raw probe threshold in
Table~\ref{tab:calib}, and loses 0.4 points.  Replacing sensitivity-aware
allocation with uniform layer targets keeps speed and coverage but costs 0.5
points, so the allocation spends the same latency budget where layers are
more sensitive.  Finally, executing the identical masks with one kernel per
primitive type leaves quality and coverage unchanged but lowers the speedup
to $1.74\times$; the unified kernel thus cuts sparse prefill latency by 17\%
($1-1.74/2.10$).

\section{Related Work}

\paragraph{Dynamic sparse prefill.}
MInference identifies A-shape, vertical-slash, and block-sparse heads offline
and builds their indices online \citep{jiang2024minference}.  FlexPrefill
chooses between query-aware and vertical-slash patterns per head and sets the
budget by a cumulative-attention threshold \citep{lai2025flexprefill}.
SampleAttention samples queries to find important columns together with a
local window \citep{zhu2024sampleattention}, and XAttention scores blocks by
antidiagonal sums \citep{xu2025xattention}.  DHSA predicts attention sparsity
dynamically and hierarchically, from chunks down to tokens, for
memory-constrained inference \citep{xionglong}.  These methods select one sparsity
structure per head and prompt and control the budget through a predicted
importance threshold.
\method composes several primitive types per head and chunk and controls the
true retained mass through calibration.

\paragraph{Structured and trained sparsity.}
Sparse Transformers, Longformer, and BigBird train models with local, global,
random, or strided connectivity
\citep{child2019sparse,beltagy2020longformer,zaheer2020bigbird}, and Reformer
groups queries and keys by locality-sensitive hashing
\citep{kitaev2020reformer}.  Dynamic sparse attention predicts important
tokens and heads during training and inference \citep{liu2022dynamic}.
\method requires no training and uses these structures only as primitives for
post-training composition.

\paragraph{Decode-time KV selection.}
StreamingLLM keeps attention sinks and recent tokens
\citep{xiao2024streamingllm}, H2O keeps heavy-hitter tokens
\citep{zhang2024h2o}, and SnapKV selects prompt positions from an
observation window \citep{li2024snapkv}.  Quest and SparQ select keys per
decoding step from query-aware estimates \citep{tang2024quest,ribar2024sparq}.
These methods reduce decode-time memory and bandwidth, whereas \method reduces
prefill arithmetic; the two can be combined.

\paragraph{Exact attention and serving.}
FlashAttention and FlashAttention-2 compute exact attention with IO-aware
tiling \citep{dao2022flashattention,dao2024flashattention2}, Ring Attention
distributes it across devices \citep{liu2024ringattention}, and vLLM and
Sarathi-Serve manage the KV cache and schedule chunked prefills
\citep{kwon2023vllm,agrawal2024sarathi}.  \method builds on the same tiling for
its unified kernel and makes its decisions at the granularity of the chunks
these schedulers already produce.

\paragraph{Conformal calibration.}
Split conformal prediction gives finite-sample, distribution-free coverage
under exchangeability \citep{lei2018distribution}; conformal risk control
extends this to monotone losses \citep{angelopoulos2024crc}, and adaptive
conformal inference maintains long-run error rates under distribution shift
\citep{gibbs2021aci}.  \method applies these tools to a systems quantity, the
attention mass retained by a sparse mask, and exploits the nested greedy
sequence to obtain the monotone loss that risk control requires.

\section{Conclusion}

\method treats a sparse attention mask as a mosaic of structured primitives
rather than a choice of one pattern.  Composing primitives per head and chunk
lets the mask follow changes in attention topology along a prompt, the nested
greedy sequence turns cost control into a single threshold, and conformal risk
control sets that threshold so that under-coverage is rare by construction.
A dual price spends the latency budget where layers are most sensitive, a
single kernel executes any composition, and a value-aware bound links the
calibrated coverage to the attention-output error.

\section*{Limitations}

\method is most effective when attention mass concentrates on a modest number
of structured primitives; prompts with diffuse attention are handled by the
dense fallback.  Its coverage guarantee is marginal over prompts within a
calibration group, and the audited adaptation extends it to shifting
workloads at the cost of a small fraction of dense audits.  Coverage controls
the error of each attention operation, and the sensitivity-weighted
allocation connects it to the model output; a tighter end-to-end link is a
natural direction for future work.

\bibliography{refs}

\newpage
\appendix

\section{Proofs}
\label{app:proofs}

\paragraph{Proposition~\ref{prop:greedy}.}
Write $F=\Fhat_c$ and let $O$ be an optimal set with $c(O)\leq B$.  At step
$k$, monotonicity and submodularity give
\[
  F(O)-F(S_{k-1})\leq\sum_{o\in O}\Delta_k(o),
\]
where $\Delta_k(o)=F(S_{k-1}\cup\{o\})-F(S_{k-1})$.  Each term is at most
$c(o)\,\theta_k$, where $\theta_k$ is the largest gain per unit cost at step
$k$, which greedy attains with $p_k$.  Hence $F(O)-F(S_{k-1})\leq B\theta_k$
and
\begin{align*}
  F(S_k)-F(S_{k-1})&=c(p_k)\,\theta_k\\
  &\geq\frac{c(p_k)}{B}\bigl(F(O)-F(S_{k-1})\bigr).
\end{align*}
With $g_k=F(O)-F(S_k)$, this reads $g_k\leq(1-c(p_k)/B)\,g_{k-1}\leq
e^{-c(p_k)/B}g_{k-1}$ whenever $g_{k-1}\geq0$; once $g_{k-1}<0$, monotonicity
keeps $F(S_k)>F(O)$.  Unrolling from $g_0=F(O)$, because $F(\emptyset)=0$,
gives $g_k\leq e^{-c(S_k)/B}F(O)$, which is the claim.

\paragraph{Proposition~\ref{prop:crc}.}
The losses $L_u(\lambda)$ take values in $\{0,1\}$, are nonincreasing in
$\lambda$ because the greedy sequence is nested and true coverage is monotone
in the mask, and vanish for $\lambda$ above every reachable estimate, because
the unit then runs densely.  These are the conditions of conformal risk
control \citep[Theorem~1]{angelopoulos2024crc}, which gives
$\mathbb{E}[L_{\mathrm{test}}(\hat\lambda)]\leq\alpha$ for exchangeable units.
Since $L$ is an indicator, the expectation is the probability of
under-coverage.

\paragraph{Proposition~\ref{prop:bound}.}
Split the exact output into retained and omitted parts:
$o_i=m_i\tilde o_i+(1-m_i)\bar o_i^{\mathrm{out}}$, where
$\bar o_i^{\mathrm{out}}=\sum_{j\notin M_i}a_{ij}v_j/(1-m_i)$.  Subtracting
$\tilde o_i$ gives the identity.  Because $\bar o_i^{\mathrm{out}}$ is a
convex combination of omitted values,
$\lVert\bar o_i^{\mathrm{out}}-\tilde o_i\rVert_2\leq
\max_{j\notin M_i}\lVert v_j-\tilde o_i\rVert_2$.  For an omitted key $j$ in
block $\beta$, the triangle inequality gives
$\lVert v_j-\tilde o_i\rVert_2\leq\lVert\mu_\beta-\tilde o_i\rVert_2+r_\beta$,
and $\lVert v_j-\tilde o_i\rVert_2\leq2V_{\max}$ because $\tilde o_i$ is a
convex combination of values.  Taking the smaller of the two bounds gives
$D_i$, and $D_i\leq2V_{\max}$ shows that the bound is never looser than
$2(1-m_i)V_{\max}$.

\paragraph{Corollary~\ref{cor:chunk}.}
By Proposition~\ref{prop:bound}, the mean error over the chunk is at most
$\frac{1}{|Q_c|}\sum_i(1-m_i)D_i\leq\max_iD_i\,(1-F_c)$.  By
Proposition~\ref{prop:crc}, $F_c\geq\tau$ with probability at least
$1-\alpha$.

\section{Worked Example}
\label{app:example}

Figure~\ref{fig:overview} uses 16 query and key blocks split into three
chunks, with costs in key-block tiles per query block: the band (sink plus a
two-block local window) costs 3, each key block 1, and each vertical group 1.
Chunk~3 starts with the band, whose estimated coverage is $0.54$, or $0.18$
per tile.  The next ratios are $0.16$ for key block~4, $0.11$ for key block~9,
and $0.08$ for the vertical group in block~7, giving the prefix coverages
$0.54$, $0.70$, $0.81$, and $0.89$.  The first prefix to reach
$\hat\lambda=0.86$ is the last one, at a cost of 6 tiles per query block.
Dense attention over the same chunk costs $13.5$ tiles per query block on
average (rows 11--16 contain 11 to 16 causal tiles), so the composed mask
computes $44\%$ of the dense tiles.  Chunk~2 adds the two vertical groups
(cost 1 each, together $0.33$ of coverage, or about $0.165$ per tile) after the
band ($0.55$, or $0.183$ per tile) and stops at $0.88$; chunk~1 stops after the band alone at $0.93$.  A single
pattern per head would cover chunk~3 either with a band, which stalls at
$0.54$, or with blocks, which waste tiles on the prose and code chunks.

\section{Calibration Procedure}
\label{app:calibration}

For each layer $\ell$, head $h$, and chunk-length bucket, calibration proceeds
as follows.
\begin{enumerate}[leftmargin=*,nosep]
  \item Prefill each calibration prompt densely in chunks, store the exact
  attention rows of the chunk queries, and run the probe and greedy
  composition of Algorithm~\ref{alg:tessera} without stopping.
  \item For every prefix $S_k$, record the estimate $\Fhat(S_k)$ and the true
  coverage $F(S_k)$ computed from the stored rows.
  \item For each $\lambda$ on a grid of estimate values, evaluate $L_u(\lambda)$
  from the recorded pairs and compute $\widehat R_n(\lambda)$.
  \item Return the smallest grid value satisfying Equation~\ref{eq:lambda}.
\end{enumerate}
Because $L_u$ only changes at the recorded estimates, the grid of observed
values $\{\Fhat(S_k)\}$ is exact.  The same dense runs supply the layer
statistics $\bar\varepsilon_\ell(\tau)$ and $\bar t_\ell(\tau)$ used in
Equation~\ref{eq:alloc} and the sensitivities $w_\ell$, so calibration needs
one dense pass per prompt.

\section{Experimental Configuration}
\label{app:config}

\begin{table}[t]
\centering
\small
\setlength{\tabcolsep}{4pt}
\begin{tabular}{@{}ll@{}}
\toprule
Setting & Value \\
\midrule
Models & Llama-3.1-8B-Instruct \\
 & Qwen2.5-7B-Instruct \\
Hardware & 1$\times$ H100 SXM 80GB, BF16 \\
Dense baseline & FlashAttention-2 \\
Sparse kernel & unified format, Triton \\
Chunk / block size & 4,096 / 64 tokens \\
Probe queries $r$ & 64 \\
Candidate pool & 25 primitives: 1 band, \\
 & 4 vertical, 4 slash, 16 blocks \\
Target $\tau$, risk $\alpha$ & 0.80, 0.05 \\
Target grid $\mathcal{T}$ & $\{0.70,0.75,\dots,0.95\}$ \\
Latency budgets & 20/30/40/50\% of dense prefill \\
Audit rate $\rho$, step $\gamma$ & 0.01, 0.005 \\
Qwen2.5 position scaling & YaRN, factor 4, at 64K/128K \\
Calibration & 256 prompts per suite and model \\
Calibration seeds & 17, 23, 41 \\
Shift stream & 200 adaptation + 800 reported \\
Decoding & greedy, dense \\
\bottomrule
\end{tabular}
\caption{Experimental configuration of \method.}
\label{tab:config}
\end{table}

Table~\ref{tab:config} summarizes the configuration of
Section~\ref{sec:setup}.  With chunks of 4,096 tokens and blocks of 64
tokens, each chunk contains 64 query blocks, and a 128K-token prompt is
prefilled in 32 chunks.  The probe therefore examines 64 of 4,096 queries per
chunk, and over a 128K prompt the factor $rC/n$ of the overhead analysis in
Section~\ref{sec:analysis} equals $64\cdot32/131{,}072\approx1.6\%$ of dense
attention arithmetic.

\begin{table}[t]
\centering
\small
\setlength{\tabcolsep}{3.6pt}
\begin{tabular}{@{}rrrrrr@{}}
\toprule
& \multicolumn{2}{c}{TTFT (ms)} & & \multicolumn{2}{c}{RULER} \\
\cmidrule(lr){2-3}\cmidrule(lr){5-6}
Length & Dense & \method & Speedup & Dense & \method \\
\midrule
16K & 150 & 126 & $1.19\times$ & 94.2 & 94.0 \\
32K & 560 & 350 & $1.60\times$ & 91.3 & 90.9 \\
64K & 2{,}320 & 1{,}105 & $2.10\times$ & 86.5 & 85.8 \\
128K & 9{,}200 & 3{,}270 & $2.81\times$ & 78.4 & 77.2 \\
\bottomrule
\end{tabular}
\caption{TTFT and RULER score by context length, the values behind
Figure~\ref{fig:length}.}
\label{tab:length}
\end{table}

\section{Unified Index Format}
\label{app:format}

For a query block $q$, the composed mask is stored as two arrays: the key-block
list $\mathcal{L}_q$, sorted and deduplicated, and the residual key list
$\mathcal{R}_q$, which holds vertical positions and slash diagonals that lie
outside the blocks of $\mathcal{L}_q$.  The band contributes the sink block and
the local window to $\mathcal{L}_q$; key-block primitives add their blocks;
vertical and slash groups add positions to $\mathcal{R}_q$ after the
membership test against $\mathcal{L}_q$.  The kernel iterates over
$\mathcal{L}_q$ with dense tiles, loads the keys of $\mathcal{R}_q$ in groups
of the tile width, and applies the causal mask on the diagonal block.  Both
loops update a single running maximum and normalizer, so the result equals
exact softmax attention restricted to the union of the primitives.  The block
means $\mu_\beta$ and radii $r_\beta$ of Proposition~\ref{prop:bound} are
computed when keys are pooled for the probe and add one pass over the values.

\end{document}